\documentclass[11pt]{article}

\usepackage[preprint]{acl}

\usepackage{times}
\usepackage{latexsym}

\usepackage[T1]{fontenc}

\usepackage[utf8]{inputenc}

\usepackage{microtype}

\usepackage{inconsolata}

\usepackage{graphicx}

\usepackage{booktabs} %
\usepackage{multirow}
\usepackage[table]{xcolor} %
\definecolor{rowblue}{HTML}{EAF2F8} %
\definecolor{rowochre}{HTML}{FBF4EA}

\usepackage{amsmath}
\usepackage{enumitem}
\usepackage{algorithm}
\usepackage{algpseudocode}
\usepackage{fontawesome5}
\newcommand{\sysname}{Self-Context}
\definecolor{rowblue}{HTML}{E6F3FF}

\title{Self-Context: Graph-Based Context Self-Management for Long-Horizon Agents}

\author{%
  Ziheng~Wang\textsuperscript{1,2,}\thanks{Equal Contributions.}, 
  Chengyi~Yang\textsuperscript{1,2,}\thanks{Project Leader.}\textsuperscript{,}\footnotemark[1], 
  Renxu~Bao\textsuperscript{1,2,}\footnotemark[1], 
  Zhishang~Xiang\textsuperscript{1,2}, 
  Chengsong~Huang\textsuperscript{4}, \\
  \textbf{Wenhao~Li}\textsuperscript{5}, 
  \textbf{Junnan~Zhu\textsuperscript{6}}, 
\textbf{Delai~Qiu\textsuperscript{3}}, 
\textbf{Yining~Wang\textsuperscript{3}}, 
\textbf{Shengping~Liu\textsuperscript{3}}, 
  \textbf{Jinsong~Su}\textsuperscript{1,2,}\thanks{Corresponding Author.}  \\
  \textsuperscript{1}Xiamen University \quad  \textsuperscript{2}Key Lab of Digital Protection and Intelligent Processing of\\ Intangible Cultural Heritage of Fujian-Taiwan (XMU), Ministry of Culture and Tourism \\
  \textsuperscript{3}Unisound\quad
  \textsuperscript{4}Washington University in St. Louis \quad
  \textsuperscript{5}Nanyang Technological University \\
  \textsuperscript{6}Institute of Automation, Chinese Academy of Sciences 
  \\
  \texttt{\{wangziheng,yangchengyi,rxbao\}@stu.xmu.edu.cn}  \quad\texttt{jssu@xmu.edu.cn}
}

\begin{document}
\maketitle

\begin{abstract}
Effective context management is essential for long-horizon agents because context is a finite resource, and context windows of any size remain subject to context pollution and information relevance concerns.
However, existing approaches assume that keeping critical findings in the interaction history is sufficient for later decisions and struggle with accumulating context noise and irreversible context compaction.
To address these challenges, we propose \textbf{\sysname{}}, a graph-based plug-and-play framework between the LLM and its native harness.
It allows the LLM to take over context management through two components: graph management for structured exploration and history management for preserving critical interaction details.
Graph management records exploration attempts and their findings in an editable working graph.
History management uses \texttt{fold} and \texttt{unfold} to replace interaction history with summary notes and restore the original history when needed.
Extensive experiments on three agent tasks show that \sysname{} improves both task performance and interaction efficiency by keeping critical findings available for later decisions and maintaining exploration coherence.
{\par\vspace{-0.2\baselineskip}\centering\small
\href{https://github.com/XMUDeepLIT/Self-Context}{\faGithub\enspace\textsf{Code}}%
\hspace{3em}%
\href{https://self-context.github.io/}{\faGlobe\enspace\textsf{Project Page}}%
\vspace{-0.4\baselineskip}\par\nobreak}

\end{abstract}

\section{Introduction}\label{sec:intro}

\begin{figure*}[t]
    \centering
    \includegraphics[width=\textwidth]{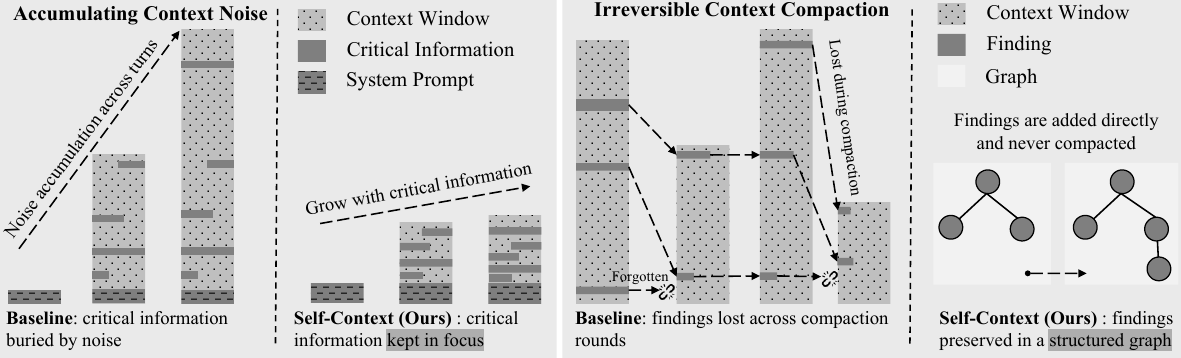}
    \caption{\textbf{Comparison of context management methods.}
    The baseline buries critical information under accumulating context noise and loses findings across compaction rounds.
    In contrast, \sysname{} keeps critical information in focus and preserves findings in a structured graph.}
    \label{fig:context_overview}
\end{figure*}

Large language models (LLMs) have enabled agents to solve complex tasks through tool use and interaction with external environments~\citep{yao2023reactsynergizingreasoningacting,shinn2023reflexionlanguageagentsverbal,jimenez2024swebenchlanguagemodelsresolve,yang2024sweagent,yao2024taubenchbenchmarktoolagentuserinteraction,anthropic_context_2025,anthropic2026managedagents,kimiteam2026kimik3openfrontier,qwen3.8-27b}.
However, extending these capabilities to long-horizon tasks requires agents to maintain coherent, goal-directed behavior across many interactions~\citep{anthropic2026harnessdesign,young2025longrunningharnesses}.
Tool results and exploration records accumulate throughout these interactions~\citep{baselinemem1}.
The agent must retain useful findings within a finite context window while leaving room for subsequent work~\citep{packer2024memgptllmsoperatingsystems,anthropic2025contextmanagement}.
Larger context windows do not eliminate context pollution or information relevance concerns because longer contexts decrease model attention~\citep{liu2023lostmiddlelanguagemodels,anthropic_context_2025}.
Context management is therefore essential for selecting and maintaining the information available to the model throughout task execution~\citep{shihipar2026seeingagent,baselinespell,yao2026arcactivereflectiondrivencontext}.

In practice, existing context management approaches fall into three categories according to who updates the context.
(1) Direct accumulation appends successive interactions to the context, as in conventional ReAct~\citep{yao2023reactsynergizingreasoningacting}.
For long-horizon tasks, the growing history can exceed the context window before the task is completed.
(2) Context compaction lets the harness compress the context near its limit to make room for continued execution~\citep{anthropic_context_2025,guo2026skillsshellcompaction}.
Such compaction can discard critical details whose importance becomes apparent only later~\citep{schwartz2026claudeshapedscience,anthropic2026managedagents}.
(3) Context self-management lets the task model revise its own context as the task proceeds~\citep{baselineselfcompact,baselinecontextfolding,baselineacm,baselineclm}.
This allows the model to adaptively decide what is most important to maintain in the context.

Despite these advances, existing approaches largely assume that keeping critical findings in the interaction history is sufficient for later decisions~\citep{anthropic_context_2025}.
However, as shown in Figure~\ref{fig:context_overview}, this assumption overlooks two challenges for long-horizon tasks in practice.
(i) \textbf{Accumulating Context Noise.} Tool results and exploration details remain in the context after they are no longer useful and accumulate over a long-horizon task~\citep{phillips2026multiagentsystems,carlini2026ccompiler,baselinemem1,baselineselfcompact}.
The accumulated noise buries critical information and causes the agent to base later decisions on obsolete tool results.
(ii) \textbf{Irreversible Context Compaction.}
Context compaction overwrites interaction history with summaries, removing the record of which approaches succeeded or failed and the evidence for those outcomes~\citep{baselinesla}.
Context self-management typically does not keep findings linked to the explored directions or keep original interaction history recoverable.
In a long-horizon task, the agent therefore retries rejected approaches or follows outdated decisions~\citep{mishrasharma2026longrunningclaude}.

To address these challenges, we propose \textbf{\sysname{}}, a graph-based plug-and-play context self-management framework for long-horizon tasks. It bridges the LLM and its native harness, allowing the LLM to take over context management through two components: graph management for structured exploration and history management for preserving critical interaction details. Specifically, graph management records exploration attempts and their findings in an editable working graph so the model can link findings, retain failure reasons, and revise conclusions as evidence changes. History management uses \texttt{fold} and \texttt{unfold} to replace interaction history with summary notes and restore the original history when needed.
Together, these components retain the structured findings that inform subsequent decisions while reducing noisy interaction details and keeping the original records recoverable.
The model is instructed to generate editing operations for graph management and history management alongside its task actions. \sysname{} then applies these operations to construct the next context.
The native harness only executes tool calls, and the model parameters remain fixed throughout execution.

We conduct extensive experiments on three challenging agent tasks to show the problems of existing context management approaches and evaluate our proposed \sysname{}.
The three task domains are search, code, and working, evaluated on BrowseComp-Plus~\citep{chen2025browsecompplusfairtransparentevaluation}, Terminal-Bench 2.1~\citep{merrill2026terminalbenchbenchmarkingagentshard}, and QwenClawBench~\citep{qwenclawbench1.1}, respectively. With two model backbones (Qwen3.6-27B and Qwen3.8-27B), most baselines fall below Vanilla Harness and are effective only on particular tasks.
\sysname{} generalizes across different agent tasks and reaches scores of 51.4\% and 69.8\% on Qwen3.6-27B and Qwen3.8-27B, improving over Vanilla Harness by 3.6 and 5.7 percentage points. Moreover, we conduct component ablations on history and graph management, showing that both are necessary for effective context management.
Our contributions are threefold:
\begin{itemize}[leftmargin=1.25em, topsep=3pt, itemsep=1pt, parsep=0pt]
    \item We show that existing context management approaches struggle with accumulating context noise and irreversible context compaction. We present the insight that the agent should jointly maintain structured findings and recoverable interaction history.
    \item We propose \sysname{}, a plug-and-play framework between the LLM and its native harness that builds the next context by applying graph and history operations generated by the model.
    \item We evaluate the framework on three agent benchmarks with two model backbones and use component ablations to assess the contributions of history and graph management.
\end{itemize}

\section{Related Work}\label{sec:related_work}

Long-horizon agents need to carry out arbitrarily long tasks within a finite context window, making it essential to retain information needed for later decisions and discard irrelevant content~\citep{guo2026skillsshellcompaction,anthropic2025contextmanagement,young2025longrunningharnesses}.
ReAct accumulates reasoning, actions, and observations in a growing context~\citep{yao2023reactsynergizingreasoningacting}, while observation masking and context editing omit older tool results from subsequent inputs~\citep{lindenbauer2025complexitytrapsimpleobservation,anthropic_contextediting_current}.

To preserve progress, agents consolidate earlier work into summaries or notes~\citep{wu2026resumunlockinglonghorizonsearch,baselineselfcompact,verma2026activecontextcompressionautonomous,zhu2026dontlosethreadempowering} or update compact state each turn~\citep{baselinemem1,hoy2026continuouscontextmanagement}.
Reflection and evidence management further support revising checklists, memory, and conclusions as evidence changes~\citep{anthropic2026agentmemory,yao2026arcactivereflectiondrivencontext,huang2026longharnessadvancingagenticreasoning}.
Context isolation also passes selected feedback or subtask results to planning or parent contexts, keeping detailed execution traces separate~\citep{baselinesla,wang2026hymemhierarchicalcontextmanagement,baselinecontextfolding}.

Other approaches let models construct subsequent inputs by editing live-context files, writing programs, or issuing editing commands~\citep{baselineclm,baselinespell,lin2026contextenvironmentprogrammaticcontext,deng2026editinglanguageteachingllm}.
Archives and retrieval tools retain access to omitted material for later queries~\citep{packer2024memgptllmsoperatingsystems,xu2026llmagentslatentcontext,li2025sculptorempoweringllmscognitive,busch2026ctxagentselfcontrolledcontext,franke2026agentcontrolledforgettingtoolusingagents,baselineacm}.
Observed tool-value reuse or declared episode dependencies can also guide history retention~\citep{kashmira2026contextrenderexecutiondependenciesagent,semenov2026compactionstructuredcontexteviction}.
Context-management decisions can be learned through reinforcement learning~\citep{pan2026contextpilotteachingagentsproactive,zhang2026memoryactionautonomouscontext} or trajectory supervision~\citep{ye2025agentfoldlonghorizonwebagents,liu-etal-2026-context,lu2026longseekerelasticcontextorchestration}.
However, irreversible context compaction separates evolving conclusions from supporting evidence~\citep{anthropic_context_2025,young2025longrunningharnesses}.

\section{Preliminary}\label{sec:preliminary}

We consider multi-turn tasks in which an agent follows a task instruction $q$ through repeated interaction with an environment.
The agent comprises a language model $\pi_\theta$ with parameters $\theta$ and a harness $\mathcal{H}$.
Let $c_t$ denote the model-facing context constructed after step $t$.
The initial context $c_0$ contains the task instruction $q$, system instructions $s$, and tool definitions.
Following the ReAct paradigm~\citep{yao2023reactsynergizingreasoningacting}, at a tool call step $t$ ($1\le t\le T$) the model generates a response conditioned on $c_{t-1}$:
\begin{equation}
(r_t,h_t,a_t)\sim\pi_\theta(\cdot\mid c_{t-1}).
\label{eq:agent_policy}
\end{equation}
Here, $r_t$ denotes the reasoning content in the \texttt{<think>} block.
The components $h_t$ and $a_t$ denote assistant content and tool calls, respectively.
The harness executes $a_t$ in the task environment and returns tool results $o_t$.
Standard ReAct extends the context by directly appending each new interaction:
\begin{equation}
c_{t}=c_{t-1}\oplus(r_t,h_t,a_t,o_t),
\label{eq:agent_interaction}
\end{equation}
where $\oplus$ denotes concatenation.
This formulation includes reasoning when the harness retains it in subsequent inputs; the implementation in Section~\ref{sec:method} stores assistant content, tool calls, and tool results in its native history.
For long-horizon agent tasks, directly accumulating interactions decreases model attention~\citep{liu2023lostmiddlelanguagemodels,anthropic_context_2025} and can exhaust the context window before task completion.
Given a window capacity of $B$ tokens, the context must satisfy $|c_t|_{\mathrm{tok}}\le B$ while leaving room for the model's response.
The harness can invoke compaction~\citep{anthropic_context_2025} to condense the history with a model that retains key decisions and unresolved issues while removing redundant tool outputs or messages:
\begin{equation}
c_{t}=\mathcal{C}_{\mathcal{H}}\bigl(c_{t-1}\oplus(r_t,h_t,a_t,o_t)\bigr),
\label{eq:harness_compaction}
\end{equation}
where $\mathcal{C}_{\mathcal{H}}$ denotes this harness-controlled compaction operation.
Here, compaction follows a predefined harness policy and may irreversibly discard details needed later.
Context self-management~\citep{baselineclm} gives the task model control over when and how to update its context during task execution:
\begin{equation}
c_{t}=f_{\theta}^{\mathrm{self}}(c_{t-1}),
\label{eq:model_directed_context}
\end{equation}
where $f_{\theta}^{\mathrm{self}}$ denotes the model-controlled context transition.
However, context self-management still faces the challenge of organizing useful findings and failure reasons while limiting noisy exploration details within the context budget.
\section{Method}\label{sec:method}

\begin{figure*}[t]
    \centering
    \includegraphics[width=\textwidth]{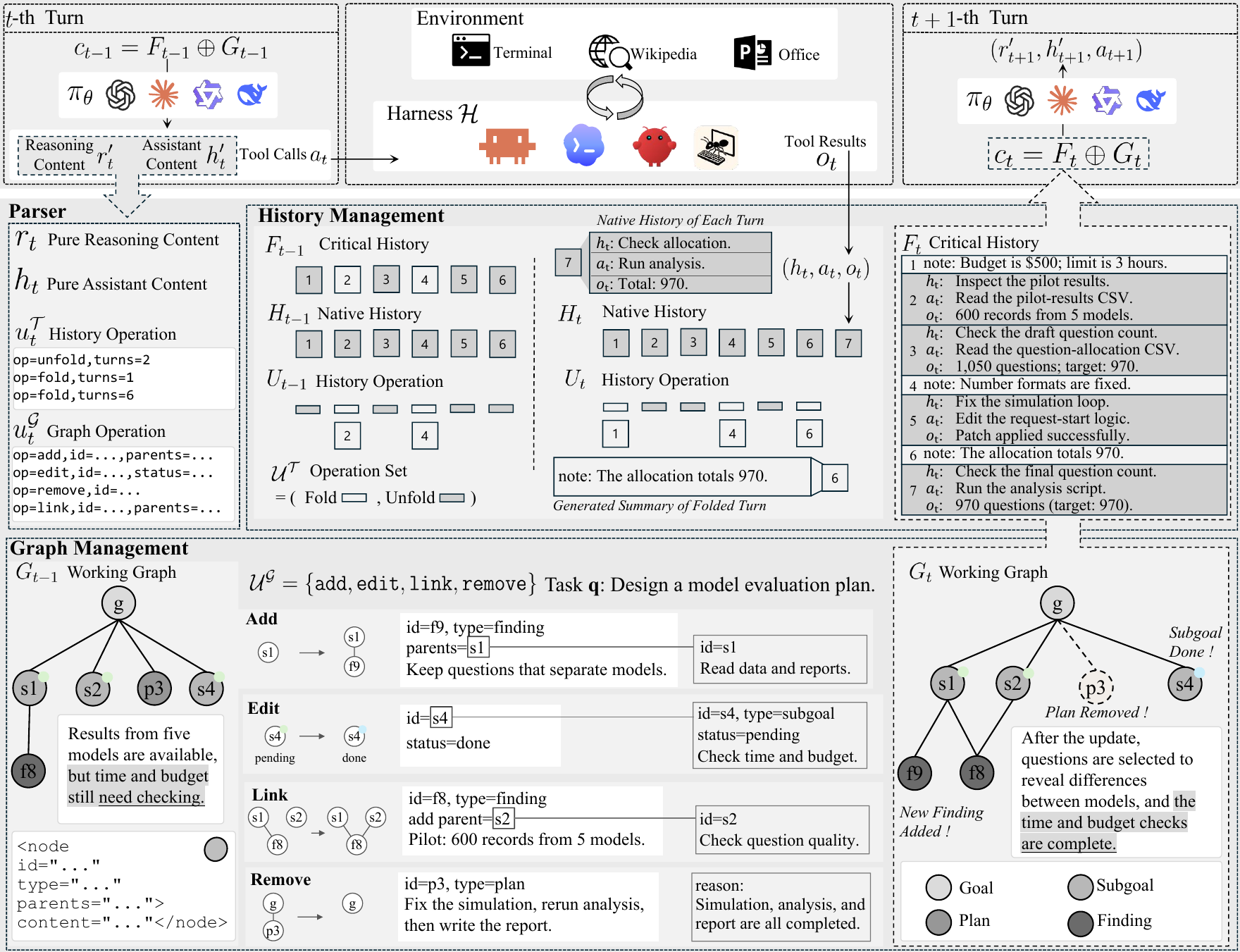}
\caption{\textbf{Overview of \sysname{}.}
    At turn $t$, the \textbf{parser} splits the model outputs $r'_t$ and $h'_t$ into pure reasoning content $r_t$, pure assistant content $h_t$, history operations $u_t^{\mathcal{T}}$, and graph operations $u_t^{\mathcal{G}}$.
    The harness $\mathcal{H}$ executes the tool calls $a_t$ to obtain the results $o_t$, and the turn $(h_t, a_t, o_t)$ extends the native history $H_{t-1}$ into $H_t$.
    \textbf{History management} updates $U_{t-1}$ with $u_t^{\mathcal{T}}$ to obtain $U_t$, which maps $H_t$ to the critical history $F_t$.
    \textbf{Graph management} applies $u_t^{\mathcal{G}}$ to $G_{t-1}$ to obtain the working graph $G_t$.
    The concatenation $c_t = F_t \oplus G_t$ is the input to $\pi_\theta$ at turn $t+1$.}
    \label{fig:context_rsi}
\end{figure*}

To support structured and efficient context self-management, we propose \textbf{\sysname{}} as a graph-based plug-and-play framework that operates between the LLM $\pi_\theta$ and the harness $\mathcal{H}$.
As illustrated in Figure~\ref{fig:context_rsi}, it combines \textbf{history management $\mathcal{T}$} (Section~\ref{sec:method_history}), which preserves access to critical interaction details, with \textbf{graph management $\mathcal{G}$} (Section~\ref{sec:method_graph}), which organizes exploration findings.
The model proposes history and graph edits alongside its task response, and \sysname{} applies these edits before constructing the next model input.
The procedure is detailed in Algorithm~\ref{alg:context_rsi}.

\subsection{\sysname{} Pipeline}
\label{sec:method_pipeline}
\sysname{} maintains a working graph $G_t$ to organize findings and explored directions so the model can revise conclusions and retain failure reasons.
The native history $H_t$ records the interaction turns through step $t$ as triples $(h_i,a_i,o_i)$ for $1\le i\le t$.
Let $U_t$ denote the accumulated history operations.
Applying these operations to $H_t$ produces the critical history $F_t$ used to construct the next context.

Formally, we initialize $H_0=F_0=c_0$ and $U_0=\emptyset$, and create a goal node containing the task description $q$ in $G_0$.
We extend the system prompt $s$ to instruct $\pi_\theta$ to generate context-management operations in a structured format alongside its task response.
The context builder then sets $c_0 \gets c_0 \oplus G_0$ for the first model call.
At interaction step $t$, the LLM $\pi_\theta$ generates a response conditioned on $c_{t-1}$:
\begin{equation}
(r_t',h_t',a_t)\sim\pi_\theta(\cdot\mid c_{t-1}),
\label{eq:rsi_generation}
\end{equation}
where $r_t'$ and $h_t'$ denote the raw reasoning content and assistant content before context-management parsing.
Moreover, the tool call content $a_t$ is provided by the native tool call parser.
\sysname{} extracts context-management operations from $r_t'$ and $h_t'$:
\begin{equation}
(r_t,h_t,u_t^{\mathcal T},u_t^{\mathcal G})
=\operatorname{Parser}(r_t',h_t'),
\label{eq:rsi_parsing}
\end{equation}
where $r_t$ and $h_t$ denote the reasoning content and the assistant content after removing context-management markup, respectively. The $u_t^{\mathcal T}$ and $u_t^{\mathcal G}$ are the history and graph operation sequences extracted from the \texttt{<graph>} block (Appendix~\ref{sec:appendix_prompt}).
For each operation type, the parser returns an empty sequence when the model emits no such operations or their format cannot be parsed.
\sysname{} returns the tool calls $a_t$ to $\mathcal H$.
The harness executes native tool calls $a_t$ and returns tool results $o_t$, or processes $h_t$ as a final response when the task terminates.
We then update the interaction critical history $F_t$ and working graph $G_t$ as
\begin{equation}
\begin{aligned}
H_t &= H_{t-1}\oplus(h_t,a_t,o_t),\\
U_t &= U_{t-1}\oplus u_t^{\mathcal T},\\
F_t &= \mathcal T(H_t,U_t),\\
G_t &= \mathcal G(G_{t-1},u_t^{\mathcal G}),
\end{aligned}
\label{eq:rsi_updates}
\end{equation}
where $\oplus$ refers to the concatenation operation.
The reasoning content $r_t$ participates in response processing but is not stored in $H_t$.
History management $\mathcal T$ produces $F_t$ by applying the accumulated operation sequence $U_t$ to the native history $H_t$ (Section~\ref{sec:method_history}).
Graph management $\mathcal G$ applies the graph operations $u_t^{\mathcal G}$ to update the working graph from $G_{t-1}$ to $G_t$ (Section~\ref{sec:method_graph}).
To keep structured findings accessible and make room for subsequent interactions, we construct the next context as:
\begin{equation}
c_t=F_t \oplus G_t.
\label{eq:rsi_context}
\end{equation}
Here, $\oplus$ concatenates $F_t$ with the serialized working graph $G_t$. The resulting $c_t$ contains the processed critical interaction history and the current structured findings.

\subsection{History Management \texorpdfstring{$\mathcal{T}$}{T}}
\label{sec:method_history}

History management preserves critical information while reducing noisy exploration details in the context. The native history $H_t$ stores the original interaction history of each turn $(h_i,a_i,o_i)$.
The processed history $F_t$ replaces each folded history with a brief summary note and leaves the rest unchanged.
The accumulated operation sequence $U_t$ determines how $H_t$ is transformed into $F_t$.
Original interaction history remains in $H_t$ for subsequent recovery.

To this end, the operation set is $\mathcal U^{\mathcal T}=\{\text{\texttt{fold}},\text{\texttt{unfold}}\}$.
Specifically, (1) \texttt{fold} replaces each selected history $(h_i, a_i, o_i)$ with a brief summary note in $F_t$; (2) \texttt{unfold} restores the original $(h_i, a_i, o_i)$ from $H_t$.
At step $t$, the model generates the operation sequence $u_t^{\mathcal T}$ with its arguments.
This sequence is concatenated with $U_{t-1}$ to obtain the accumulated sequence $U_t$.
The component $\mathcal T$ then applies $U_t$ to the updated history $H_t$ to produce $F_t$, as defined in Eq.~\ref{eq:rsi_updates}.
Restoration is subject to history availability and the context budget.

\subsection{Graph Management \texorpdfstring{$\mathcal{G}$}{G}}
\label{sec:method_graph}

Graph management organizes findings and explored directions into an editable working graph $G_t=(V_t,E_t)$.
This structured record allows the model to revise conclusions as evidence changes and retain failure reasons for subsequent decisions.
Each node in $V_t$ has a stable identifier, text content, and optional metadata supplied by the model. The type of each node is chosen by the model to indicate its role in exploration.
The runtime retains retracted node records internally and serializes only visible nodes into the model context.
Directed edges in $E_t$ represent parent relations and allow a node to connect to multiple lines of exploration.

Graph updates use the operation set $\mathcal U^{\mathcal G}=\{\text{\texttt{add}},\text{\texttt{edit}},\text{\texttt{link}},\text{\texttt{remove}}\}$.
Specifically, (1) \texttt{add} creates nodes for findings, conclusions, or failure reasons;
(2) \texttt{edit} revises node content or attributes;
(3) \texttt{link} adds parent relations between nodes;
(4) \texttt{remove} retracts a node from the graph presented to the model while retaining its internal record.
At step $t$, the model generates $u_t^{\mathcal G}$ as a sequence of these operations with their arguments.
The component $\mathcal G$ applies them sequentially to $G_{t-1}$ to produce $G_t$, as defined in Eq.~\ref{eq:rsi_updates}.
An empty sequence leaves the graph unchanged.
Errors are reported in the next context while applicable changes persist.

Together, graph and history management preserve structured findings in $G_t$ while reducing noisy exploration details in $F_t$.
\section{Experiments}\label{sec:exp}
\begin{table*}[!t]
\small
\centering
\renewcommand{\arraystretch}{1.1}
\setlength{\tabcolsep}{2.2pt}
\begin{tabular}{lcccccccc}
\toprule
\multicolumn{1}{c}{\multirow{2}{*}{\textbf{Method}}} & \multicolumn{2}{c}{\textbf{BrowseComp-Plus}} & \multicolumn{2}{c}{\textbf{Terminal-Bench 2.1}} & \multicolumn{2}{c}{\textbf{QwenClawBench}} & \multicolumn{2}{c}{\textbf{Macro Avg.}} \\
\cmidrule(lr){2-3}\cmidrule(lr){4-5}\cmidrule(lr){6-7}\cmidrule(lr){8-9}
 & Acc. (\%) $\uparrow$ & Turns $\downarrow$ & Success (\%) $\uparrow$ & Turns $\downarrow$ & Score (\%) $\uparrow$ & Turns $\downarrow$ & Score (\%) $\uparrow$ & Turns $\downarrow$ \\
\midrule
\multicolumn{9}{c}{\cellcolor[HTML]{EFEFEF}\textbf{Qwen3.6-27B}~\cite{qwen3.6-27b}} \\
\midrule
Vanilla Harness & $41.6{\color{gray}\,\scriptstyle\pm\,0.5}$ & $15.9$ & $49.4{\color{gray}\,\scriptstyle\pm\,1.9}$ & $49.4$ & $52.3{\color{gray}\,\scriptstyle\pm\,0.9}$ & $11.7$ & $47.8$ & $25.7$ \\
Mem1~\cite{baselinemem1} & $28.7{\color{gray}\,\scriptstyle\pm\,0.7}$ & $24.0$ & $21.3{\color{gray}\,\scriptstyle\pm\,1.9}$ & $78.6$ & $31.7{\color{gray}\,\scriptstyle\pm\,1.5}$ & $38.2$ & $27.2$ & $46.9$ \\
Spell~\cite{baselinespell} & $23.8{\color{gray}\,\scriptstyle\pm\,1.4}$ & $20.9$ & $30.0{\color{gray}\,\scriptstyle\pm\,2.8}$ & $13.5$ & $33.1{\color{gray}\,\scriptstyle\pm\,1.7}$ & $8.2$ & $29.0$ & $14.2$ \\
SLA~\cite{baselinesla} & $34.5{\color{gray}\,\scriptstyle\pm\,0.2}$ & $22.8$ & $33.7{\color{gray}\,\scriptstyle\pm\,1.1}$ & $74.5$ & $37.9{\color{gray}\,\scriptstyle\pm\,3.2}$ & $49.9$ & $35.4$ & $49.1$ \\
Self-Compact~\cite{baselineselfcompact} & $33.3{\color{gray}\,\scriptstyle\pm\,0.1}$ & $15.0$ & $36.3{\color{gray}\,\scriptstyle\pm\,3.6}$ & $56.4$ & $48.6{\color{gray}\,\scriptstyle\pm\,1.8}$ & $17.0$ & $39.4$ & $29.5$ \\
Context-Folding~\cite{baselinecontextfolding} & $\mathbf{49.8}{\color{gray}\,\scriptstyle\pm\,0.7}$ & $25.2$ & $40.1{\color{gray}\,\scriptstyle\pm\,1.7}$ & $46.5$ & $49.3{\color{gray}\,\scriptstyle\pm\,0.3}$ & $10.2$ & $46.4$ & $27.3$ \\
CLM~\cite{baselineclm} & $46.2{\color{gray}\,\scriptstyle\pm\,1.4}$ & $24.5$ & $42.7{\color{gray}\,\scriptstyle\pm\,4.1}$ & $54.3$ & $50.2{\color{gray}\,\scriptstyle\pm\,1.2}$ & $30.0$ & $46.4$ & $36.3$ \\
ACM~\cite{baselineacm} & $43.1{\color{gray}\,\scriptstyle\pm\,1.3}$ & $16.4$ & $45.3{\color{gray}\,\scriptstyle\pm\,0.6}$ & $55.4$ & $52.5{\color{gray}\,\scriptstyle\pm\,2.2}$ & $24.9$ & $47.0$ & $32.2$ \\
\rowcolor{rowblue}
\textbf{\sysname{} (Ours)} & $47.3{\color{gray}\,\scriptstyle\pm\,0.7}$ & $17.5$ & $\mathbf{53.6}{\color{gray}\,\scriptstyle\pm\,3.6}$ & $40.1$ & $\mathbf{53.2}{\color{gray}\,\scriptstyle\pm\,0.6}$ & $9.6$ & $\mathbf{51.4}$ & $22.4$ \\
\midrule
\multicolumn{9}{c}{\cellcolor[HTML]{EFEFEF}\textbf{Qwen3.8-27B}~\cite{qwen3.8-27b}} \\
\midrule
Vanilla Harness & $53.1{\color{gray}\,\scriptstyle\pm\,1.8}$ & $14.5$ & $74.2{\color{gray}\,\scriptstyle\pm\,1.1}$ & $49.3$ & $65.0{\color{gray}\,\scriptstyle\pm\,1.1}$ & $17.1$ & $64.1$ & $27.0$ \\
SLA~\cite{baselinesla} & $40.7{\color{gray}\,\scriptstyle\pm\,0.6}$ & $21.7$ & $21.7{\color{gray}\,\scriptstyle\pm\,3.6}$ & $90.2$ & $24.0{\color{gray}\,\scriptstyle\pm\,0.7}$ & $58.7$ & $28.8$ & $56.9$ \\
Mem1~\cite{baselinemem1} & $36.6{\color{gray}\,\scriptstyle\pm\,0.4}$ & $13.5$ & $22.5{\color{gray}\,\scriptstyle\pm\,1.1}$ & $83.8$ & $33.0{\color{gray}\,\scriptstyle\pm\,1.2}$ & $55.7$ & $30.7$ & $51.0$ \\
Spell~\cite{baselinespell} & $38.7{\color{gray}\,\scriptstyle\pm\,0.4}$ & $19.8$ & $49.1{\color{gray}\,\scriptstyle\pm\,4.7}$ & $12.6$ & $46.8{\color{gray}\,\scriptstyle\pm\,1.3}$ & $8.8$ & $44.9$ & $13.7$ \\
Self-Compact~\cite{baselineselfcompact} & $42.9{\color{gray}\,\scriptstyle\pm\,0.7}$ & $11.9$ & $56.9{\color{gray}\,\scriptstyle\pm\,2.8}$ & $52.4$ & $61.9{\color{gray}\,\scriptstyle\pm\,0.8}$ & $20.4$ & $53.9$ & $28.2$ \\
Context-Folding~\cite{baselinecontextfolding} & $55.3{\color{gray}\,\scriptstyle\pm\,0.9}$ & $22.2$ & $61.4{\color{gray}\,\scriptstyle\pm\,0.6}$ & $50.6$ & $61.7{\color{gray}\,\scriptstyle\pm\,0.2}$ & $20.3$ & $59.5$ & $31.0$ \\
CLM~\cite{baselineclm} & $43.6{\color{gray}\,\scriptstyle\pm\,0.2}$ & $18.9$ & $65.2{\color{gray}\,\scriptstyle\pm\,1.1}$ & $46.8$ & $64.3{\color{gray}\,\scriptstyle\pm\,3.6}$ & $26.2$ & $57.7$ & $30.6$ \\
ACM~\cite{baselineacm} & $53.0{\color{gray}\,\scriptstyle\pm\,1.2}$ & $15.0$ & $65.9{\color{gray}\,\scriptstyle\pm\,3.9}$ & $48.1$ & $69.7{\color{gray}\,\scriptstyle\pm\,1.6}$ & $23.4$ & $62.9$ & $28.8$ \\
\rowcolor{rowblue}
\textbf{\sysname{} (Ours)} & $\mathbf{57.3}{\color{gray}\,\scriptstyle\pm\,0.3}$ & $15.4$ & $\mathbf{82.0}{\color{gray}\,\scriptstyle\pm\,1.9}$ & $33.6$ & $\mathbf{70.2}{\color{gray}\,\scriptstyle\pm\,1.4}$ & $12.8$ & $\mathbf{69.8}$ & $20.6$ \\
\bottomrule
\end{tabular}
\caption{Results on three benchmarks with Qwen3.6-27B and Qwen3.8-27B.
Performance is mean $\pm$ standard deviation over three runs, and Turns is the mean number of interaction turns.
\textbf{Bold} marks the best performance.}
\label{tab:main_results}
\end{table*}

This section presents a comprehensive evaluation of \sysname{} across three agent benchmarks and two model backbones.
Our experiments address the following three research questions.
\textbf{RQ1 (Main Results):} How does \sysname{} compare with baselines in task performance and interaction efficiency across domains and model backbones?
\textbf{RQ2 (Ablation Study):} How do history management and graph management contribute individually and jointly to task performance?
\textbf{RQ3 (Analysis):} How does \sysname{} influence agents' exploration and context-management behavior? Furthermore, case studies are provided in Appendix~\ref{sec:appendix_cases}.

\subsection{Experimental Setup}\label{sec:exp_settings}
\textbf{Benchmarks and Evaluation.}
We evaluate our proposed \sysname{} across three distinct domains using BrowseComp-Plus~\citep{chen2025browsecompplusfairtransparentevaluation} for \emph{search}, Terminal-Bench 2.1~\citep{merrill2026terminalbenchbenchmarkingagentshard} for \emph{code}, and QwenClawBench~\citep{qwenclawbench1.1} for \emph{working}.
The primary metrics are answer accuracy for BrowseComp-Plus, task success rate for Terminal-Bench 2.1, and the score for QwenClawBench.
All performance metrics are expressed as percentages.
We evaluate \sysname{} and all baselines using Qwen3.6-27B and Qwen3.8-27B as model backbones.
For each benchmark, we report performance as mean $\pm$ standard deviation over three individual runs.
Interaction efficiency is measured by Turns, the mean number of interaction turns.
Macro Avg. gives equal weight to the three benchmarks for both performance and Turns.
Benchmarks and evaluation details are provided in Appendix~\ref{sec:appendix_benchmarks}.

\textbf{Baselines.}
We compare \sysname{} against Vanilla Harness and seven baselines for context management and agent execution.
Vanilla Harness is a ReAct search agent with BM25 retrieval~\citep{robertson2009probabilistic} on BrowseComp-Plus, mini-SWE-agent~\citep{yang2024sweagent} on Terminal-Bench 2.1, and OpenClaw\footnote{\label{fn:openclaw}\url{https://github.com/openclaw/openclaw}} on QwenClawBench.
We include Mem1~\citep{baselinemem1} and Self-Compact~\citep{baselineselfcompact} for memory consolidation and adaptive compaction.
Additional context-management baselines are Context-Folding~\citep{baselinecontextfolding}, ACM~\citep{baselineacm}, and CLM~\citep{baselineclm}.
We also compare with SLA~\citep{baselinesla} and Spell~\citep{baselinespell} as alternative agent execution frameworks.
Baseline details are provided in Appendix~\ref{sec:appendix_baselines}.

\subsection{Main Results (RQ1)}\label{sec:exp_main_results}

\begin{table*}[!t]
\centering
\renewcommand{\arraystretch}{1.1}
\setlength{\tabcolsep}{3pt}
\begin{tabular}{lcccccccc}
\toprule
\multicolumn{1}{c}{\multirow{2}{*}{\textbf{Method}}} & \multicolumn{2}{c}{\textbf{BrowseComp-Plus}} & \multicolumn{2}{c}{\textbf{Terminal-Bench 2.1}} & \multicolumn{2}{c}{\textbf{QwenClawBench}} & \multicolumn{2}{c}{\textbf{Macro Avg.}} \\
\cmidrule(lr){2-3}\cmidrule(lr){4-5}\cmidrule(lr){6-7}\cmidrule(lr){8-9}
 & Acc. (\%) $\uparrow$ & Turns $\downarrow$ & Success (\%) $\uparrow$ & Turns $\downarrow$ & Score (\%) $\uparrow$ & Turns $\downarrow$ & Score (\%) $\uparrow$ & Turns $\downarrow$ \\
\midrule
\textbf{\sysname{}} & $\mathbf{57.3}{\color{gray}\,\scriptstyle\pm\,0.3}$ & $15.4$ & $\mathbf{82.0}{\color{gray}\,\scriptstyle\pm\,1.9}$ & $33.6$ & $\mathbf{70.2}{\color{gray}\,\scriptstyle\pm\,1.4}$ & $12.8$ & $\mathbf{69.8}$ & $20.6$ \\
\midrule
w/o $\mathcal{T}$ & $56.7{\color{gray}\,\scriptstyle\pm\,0.5}$ & $13.9$ & $68.9{\color{gray}\,\scriptstyle\pm\,0.6}$ & $35.9$ & $66.4{\color{gray}\,\scriptstyle\pm\,1.2}$ & $15.6$ & $64.0$ & $21.8$ \\
w/o $\mathcal{G}$ & $48.5{\color{gray}\,\scriptstyle\pm\,0.7}$ & $18.2$ & $68.9{\color{gray}\,\scriptstyle\pm\,2.8}$ & $40.2$ & $66.3{\color{gray}\,\scriptstyle\pm\,1.7}$ & $17.1$ & $61.2$ & $25.2$ \\
w/o $\mathcal{T}$ and $\mathcal{G}$ & $41.0{\color{gray}\,\scriptstyle\pm\,1.0}$ & $14.5$ & $76.4{\color{gray}\,\scriptstyle\pm\,4.1}$ & $35.7$ & $55.5{\color{gray}\,\scriptstyle\pm\,1.3}$ & $12.7$ & $57.6$ & $21.0$ \\
\bottomrule
\end{tabular}
\caption{Component ablations conducted on Qwen3.8-27B.}
\label{tab:ablation_study}
\end{table*}

Table~\ref{tab:main_results} summarizes the main comparisons across three benchmarks and two model backbones.
RQ1 is addressed by the following three observations.

\textbf{\sysname{} improves overall performance over competing baselines.}
Several baselines perform below Vanilla Harness in macro-average score.
For Qwen3.8-27B, ACM and CLM score 62.9\% and 57.7\%, respectively, compared with 64.1\% for Vanilla Harness.
However, \sysname{} reaches 69.8\% and improves over Vanilla Harness by 5.7 percentage points.
The same trend holds with Qwen3.6-27B, where \sysname{} raises the macro-average score from 47.8\% to 51.4\%.
It also improves over Vanilla Harness on all three benchmarks with both backbones.
These results suggest that jointly organizing exploration findings within a graph and preserving critical interaction details offers an effective design for context management.

\textbf{\sysname{} generalizes across agent domains and model backbones.}
We evaluate \sysname{} on search, code, and working with BrowseComp-Plus, Terminal-Bench 2.1, and QwenClawBench, respectively.
With both Qwen3.6-27B and Qwen3.8-27B, \sysname{} outperforms the other evaluated methods on Terminal-Bench 2.1 and QwenClawBench.
On BrowseComp-Plus, it also outperforms them with Qwen3.8-27B.
It falls below Context-Folding only with Qwen3.6-27B, at 47.3\% against 49.8\%.
These results indicate that the gain transfers across search, code, and working for both model backbones.

\textbf{\sysname{} achieves a better balance between task performance and interaction efficiency.}
The performance gains are accompanied by shorter interaction sequences on Terminal-Bench 2.1 and QwenClawBench.
For Qwen3.8-27B on Terminal-Bench 2.1, success increases from 74.2\% to 82.0\% while turns decrease from 49.3 to 33.6.
On QwenClawBench, the score rises from 65.0\% to 70.2\% as turns fall from 17.1 to 12.8.
Relative to Vanilla Harness, macro-average turns are reduced by 12.8\% with Qwen3.6-27B and 23.7\% with Qwen3.8-27B.
BrowseComp-Plus uses slightly more turns with both backbones while achieving higher accuracy.
Thus, stronger task performance can accompany shorter interaction sequences, particularly in code and working tasks.

\begin{figure*}[t]
    \centering
    \includegraphics[width=0.85\textwidth]{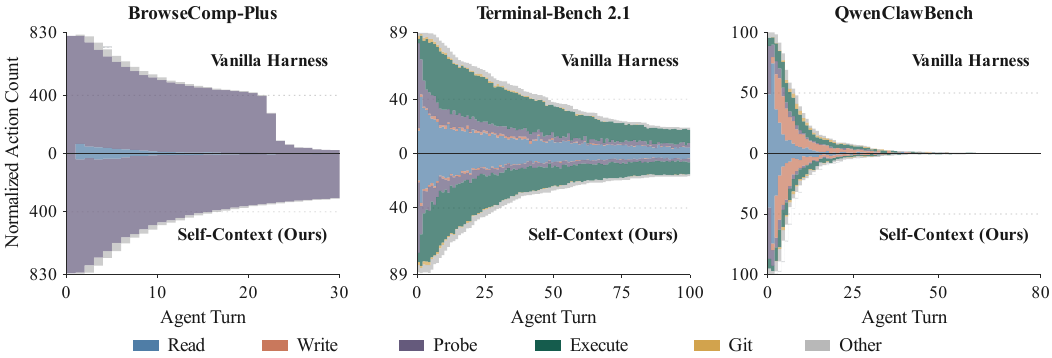}
    \caption{Distribution of action types over agent turns.
    For each benchmark, Vanilla Harness is plotted above the axis and \sysname{} below, both with Qwen3.6-27B.}
    \label{fig:action_distribution}
\end{figure*}

\subsection{Ablation Study (RQ2)}\label{sec:exp_ablation}
To address RQ2, Table~\ref{tab:ablation_study} compares \sysname{} with three ablated variants using Qwen3.8-27B.
The first two variants disable history management $\mathcal T$ or graph management $\mathcal G$.
The third removes both components and retains the XML format.

\textbf{w/o $\mathcal T$.}
We disable history management and keep graph management.
The macro-average score falls from 69.8\% to 64.0\%.
Terminal-Bench 2.1 accounts for most of this loss. Success falls from 82.0\% to 68.9\%.
These code tasks run through long terminal interactions, so the unreduced tool results remain in the context used by later commands.
QwenClawBench falls by 3.8 percentage points and BrowseComp-Plus falls by 0.6 percentage points.
History management is therefore needed to limit accumulating context noise.

\textbf{w/o $\mathcal G$.}
We remove graph management and keep history management.
The macro-average score falls from 69.8\% to 61.2\%.
Terminal-Bench 2.1 falls from 82.0\% to 68.9\%.
Later commands in these code tasks depend on which approaches have already failed.
BrowseComp-Plus falls from 57.3\% to 48.5\%.
Search needs the findings and explored directions that connect retrieved evidence to the current answer.
QwenClawBench falls by 3.9 percentage points.
History management without graph management therefore removes the exploration state that later decisions use.

\textbf{w/o $\mathcal T$ and $\mathcal G$.}
To examine the effect of additionally introducing the XML format, we remove history management and graph management and retain the XML format.
To ensure format consistency, task actions are submitted inside \texttt{<commit>} rather than through the native tool interface.
The macro-average score falls from 69.8\% to 57.6\%.
Most of this loss comes from BrowseComp-Plus and QwenClawBench, which fall from 57.3\% to 41.0\% and from 70.2\% to 55.5\%.
Search and working both lose the structured findings and the managed history that later decisions use.
Terminal-Bench 2.1 falls from 82.0\% to 76.4\%.
Because the model must follow these extra XML instructions, the macro-average score also falls below Vanilla Harness.
\sysname{} therefore depends on strong instruction-following ability.

History management retains the critical history, while graph management organizes what has been explored into a structured graph.
Both contribute to performance on long-horizon agentic tasks.

\begin{figure}[t]
    \centering
    \includegraphics[width=\columnwidth]{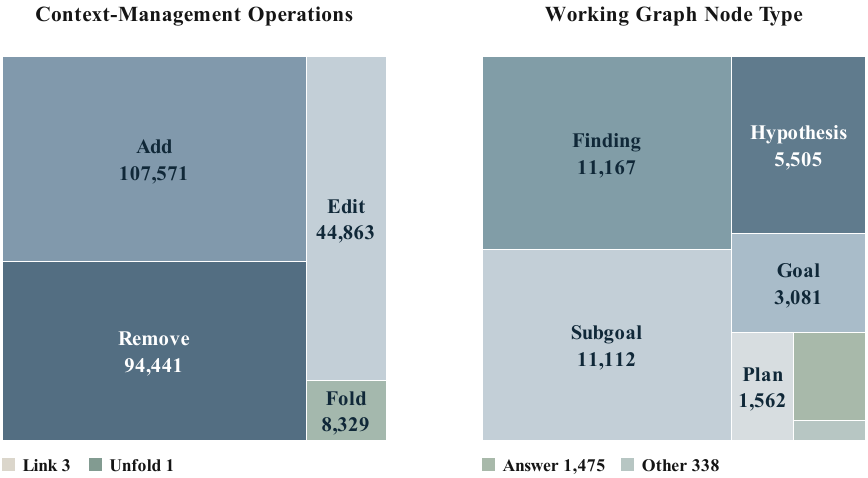}
    \caption{Counts of context-management operations (left) and working-graph node types (right) of \sysname{} with Qwen3.6-27B across three benchmarks.}
    \label{fig:graph_treemaps}
\end{figure}

\subsection{Analysis (RQ3)}\label{sec:exp_analysis}
To address RQ3, we analyze native actions and context-management records with Qwen3.6-27B. Further analysis is given in Appendix~\ref{sec:appendix_behavior}. 

\textbf{\sysname{} searches more when browsing and uses fewer actions elsewhere, with dominant actions unchanged.}
As shown in Figure~\ref{fig:action_distribution}, both \sysname{} and Vanilla Harness are dominated by search on BrowseComp-Plus and by execution on Terminal-Bench 2.1.
On QwenClawBench, Read and Write are the main action types for both methods.
On BrowseComp-Plus, \sysname{} raises Probe activity by 11.8\% and lowers Read activity by 9.6\% relative to Vanilla Harness, indicating that the agent searches more broadly and reads more selectively.
On Terminal-Bench 2.1, Execute activity falls by 17.2\%.
On QwenClawBench, Read, Write, and Execute activities fall by 15.6\%, 17.4\%, and 30.4\%, respectively.
Mean scores on both benchmarks rise despite these reductions, showing that the agent achieves more with fewer actions.

\textbf{With \sysname{}, the agent prunes and revises its working graph instead of letting it grow.}
As illustrated in the left panel of Figure~\ref{fig:graph_treemaps}, the ratio of \texttt{remove} to \texttt{add} operations is 0.88, which shows that content leaves the graph nearly as fast as it enters.
A further 17.6\% are \texttt{edit} operations that correct existing nodes in place rather than appending new ones, suggesting that the agent revises earlier conclusions as new information arrives. Solving a task therefore involves continually pruning and correcting earlier evidence as new findings arrive, not merely accumulating it.

\textbf{The agent uses the graph to break tasks down and to test hypotheses against evidence.}
In the right panel of Figure~\ref{fig:graph_treemaps}, Goal and Subgoal nodes account for 41.5\% of the graph, with a mean of 3.6 Subgoals per Goal, showing that the agent decomposes each goal into smaller steps before acting on it.
Hypothesis and Finding nodes account for 16.1\% and 32.6\%, respectively, or approximately two Findings per Hypothesis.
This distribution is consistent with hypothesis-driven exploration, in which the agent proposes explanations and then gathers evidence to confirm or reject them.

\section{Conclusion}\label{sec:conclusion}
We introduced \sysname{}, a plug-and-play framework for context self-management that addresses accumulating context noise and irreversible context compaction while retaining native task tools.
Combining an editable working graph with selective history folding lets the model organize findings, revise exploration state, and restore earlier turns when needed.
Experiments on three benchmarks and two backbones show that \sysname{} outperforms Vanilla Harness in all domains with fewer turns on code and working tasks, and ablations confirm the role of both components.
Overall, \sysname{} offers the research community a promising direction for building long-horizon agents.
\section*{Limitations}
\sysname{} relies on the task model to select useful findings and follow the context-editing protocol.
The runtime checks operation structure and node references while leaving factual validation to the agent.
Incorrect findings can persist, and premature folding can hide details needed later.
Unfolding can restore folded turns only within the context budget.

Graph serialization, management requests, and repair calls add inference work.
Changes to earlier context can also reduce prefix-cache reuse.
Interaction turns measure environment progress rather than total inference cost.
The capacity safeguard uses previous token usage to estimate request size and can leave an oversized request when fixed content is large.

The evaluation covers two backbones and three agent benchmarks.
Transfer to other model families depends on their instruction-following behavior.
The baseline adapters retain framework-specific budgets and accounting units.

\bibliography{custom}

\clearpage

\appendix

\section{Method Details}\label{sec:appendix_method_details}

\subsection{Algorithm}\label{sec:appendix_algorithm}

Algorithm~\ref{alg:context_rsi} formalizes one episode of \sysname{}.
At each turn, the policy $\pi_\theta$ generates a reply from the current context, and the parser separates the history operations $u_t^{\mathcal{T}}$ and the graph operations $u_t^{\mathcal{G}}$ from it.
These operations update the operation set $U_t$ and the working graph $G_t$.
The harness $\mathcal{H}$ executes the tool calls $a_t$ to obtain the tool results $o_t$, and the turn $(h_t, a_t, o_t)$ extends $H_{t-1}$ into the native history $H_t$.
Applying $U_t$ to $H_t$ then yields the critical history $F_t$, which is concatenated with $G_t$ to form the context of the next turn.

\begin{algorithm}[h]
\caption{\sysname{}: Model-Controlled Context Updates}
\label{alg:context_rsi}
\begin{algorithmic}[1]
\Require Task $q$, initial context $c_0$, policy $\pi_\theta$, harness $\mathcal{H}$, step limit $T$
\Ensure Task outcome, or resource-limit termination
\State $H_0\gets c_0$
\State $U_0\gets\emptyset,\quad F_0\gets H_0$
\State $G_0\gets\operatorname{GoalGraph}(q)$
\State $c_0 \gets c_0 \oplus G_0$
\For{$t=1,\ldots,T$}
    \If{resource budget exhausted}
        \State \Return ResourceLimit
    \EndIf
    \State $(r_t',h_t',a_t)\sim\pi_\theta(\cdot\mid c_{t-1})$
    \State $(r_t,h_t,u_t^{\mathcal T},u_t^{\mathcal G})\gets$
    \Statex \hspace{\algorithmicindent}\hspace{\algorithmicindent}$\operatorname{Parser}(r_t',h_t')$
    \State $U_t\gets U_{t-1}\oplus u_t^{\mathcal T}$
    \State $G_t\gets G_{t-1}$
    \If{$u_t^{\mathcal G}\ne\emptyset$}
        \State $G_t\gets\mathcal{G}(G_{t-1},u_t^{\mathcal G})$
    \EndIf
    \State Deliver the tool calls $a_t$ to $\mathcal H$
    \State $o_t\gets$ tool results from $\mathcal{H}$, or $\emptyset$ if no tool is executed
    \State $H_t\gets H_{t-1}\oplus(h_t,a_t,o_t)$
    \State $F_t\gets\mathcal T(H_t,U_t)$
    \If{$\operatorname{Terminated}(\mathcal{H},h_t,a_t,o_t)$}
        \State \Return $\operatorname{Outcome}(\mathcal{H},h_t,a_t,o_t)$
    \EndIf
    \State $c_t \gets F_t \oplus G_t$
\EndFor
\State \Return ResourceLimit
\end{algorithmic}
\end{algorithm}

\subsection{Prompt}\label{sec:appendix_prompt}
\begingroup
\definecolor{scPromptRule}{HTML}{A9A9A9}
\definecolor{scPromptBody}{HTML}{F5F5F5}
\setlength{\fboxrule}{0.45pt}
\setlength{\fboxsep}{0pt}
\newsavebox{\scWorkingGraphPromptBox}
\begin{lrbox}{\scWorkingGraphPromptBox}
\begin{minipage}{\dimexpr\linewidth-2\fboxrule\relax}
\setlength{\parindent}{0pt}
\setlength{\parskip}{0pt}
{\setlength{\fboxsep}{4pt}%
\colorbox{scPromptRule}{%
\parbox{\dimexpr\linewidth-8pt\relax}{%
\fontsize{9.5}{11}\selectfont\strut\textbf{Prompt for Self-Context}}}}\par
\vspace{5pt}
\hspace*{6pt}%
\begin{minipage}{\dimexpr\linewidth-12pt\relax}
\fontsize{9}{10.25}\selectfont
\raggedright
\setlength{\parindent}{0pt}
\setlength{\parskip}{2pt}
Alongside this conversation you keep a working graph. It is shown to you at the end of every turn and it persists even when older turns of the conversation are trimmed. It is yours: record what you have established and the lines of work you are pursuing.

Before your normal reply, write a \texttt{<graph>} block holding \textbf{ONLY} the changes you want to make, then reply exactly as instructed above (same format, same tools, nothing else changes):

{\ttfamily\setlength{\parskip}{0pt}
\noindent <graph>\par
\noindent\hangindent=1em\hangafter=1\hspace*{1em}<node op="add" id="s1" type="subgoal" parents="g" status="active">find where the timeout is set</node>\par
\noindent\hangindent=1em\hangafter=1\hspace*{1em}<node op="add" id="f1" type="finding" parents="s1" source="src/client.py:88">timeout defaults to 30s, read from CONFIG</node>\par
\noindent\hangindent=1em\hangafter=1\hspace*{1em}<node op="add" id="h1" type="hypothesis" parents="f1">the retry wrapper ignores it</node>\par
\noindent\hspace*{1em}<node op="edit" id="s1" status="done"/>\par
\noindent\hspace*{1em}<node op="link" id="f1" parents="s2"/>\par
\noindent\hspace*{1em}<node op="remove" id="h1"/>\par
\noindent </graph>\par}

\begin{list}{\textbullet}{%
\setlength{\leftmargin}{1em}%
\setlength{\labelwidth}{0.6em}%
\setlength{\labelsep}{0.4em}%
\setlength{\itemindent}{0pt}%
\setlength{\topsep}{2pt}%
\setlength{\partopsep}{0pt}%
\setlength{\itemsep}{1pt}%
\setlength{\parsep}{0pt}}
\item Types, statuses and attributes are yours to choose; the ones above are examples. The fixed parts are the \texttt{<node>} tag, \texttt{op} (add / edit / link / remove), \texttt{id} and \texttt{parents}.
\item After a result that bears on the task, add \textbf{ONE} node stating what you established and where (file:line, command, document id, URL). Do not narrate the action you are about to take.
\item Record dead ends too (what you tried and why it failed), so you do not try them again once the turns that showed them are gone.
\item Keep one node holding your current best answer, fix or working hypothesis, and edit it as the evidence changes.
\item \texttt{remove} only what later evidence disproved. \texttt{parents="a,b"} (or \texttt{link}) when a conclusion rests on two lines of work.
\item When the graph shows the task is done, finish rather than re-checking.
\item The conversation is yours to edit too. Once a turn's result is captured in the graph (or turned out useless), fold it: \texttt{<node op="fold" turns="3,5"/>} replaces those turns' results with a one-line stub, keeping your context short and focused. Record what you need \textbf{BEFORE} folding. Write what the folded turns showed as the fold's text, e.g.\ \texttt{<node op="fold" turns="3">doc 14851: show's page, names the pet -{}> f2</node>}; that line replaces them. \texttt{<node op="unfold" turns="3"/>} brings a result back. The turn numbers are listed under the graph.
\item An empty \texttt{<graph></graph>} is fine when nothing changed.
\item You manage this context yourself. Under the graph you see its current size against the model's window and how many turns ago the graph last changed. Nothing is trimmed for you until the window itself is about to overflow, so keep the context lean by folding what the graph already holds, and reorganize the graph whenever you judge it useful \mbox{-{}-} for example when several turns have added nothing new.
\end{list}
\end{minipage}\par
\vspace{6pt}
\end{minipage}
\end{lrbox}
\noindent\fcolorbox{scPromptRule}{scPromptBody}{\usebox{\scWorkingGraphPromptBox}}\par
\endgroup

\section{Case Studies}\label{sec:appendix_cases}
\paragraph{History Management. }

\begin{figure*}[!t]
    \centering
    \includegraphics[width=\textwidth]{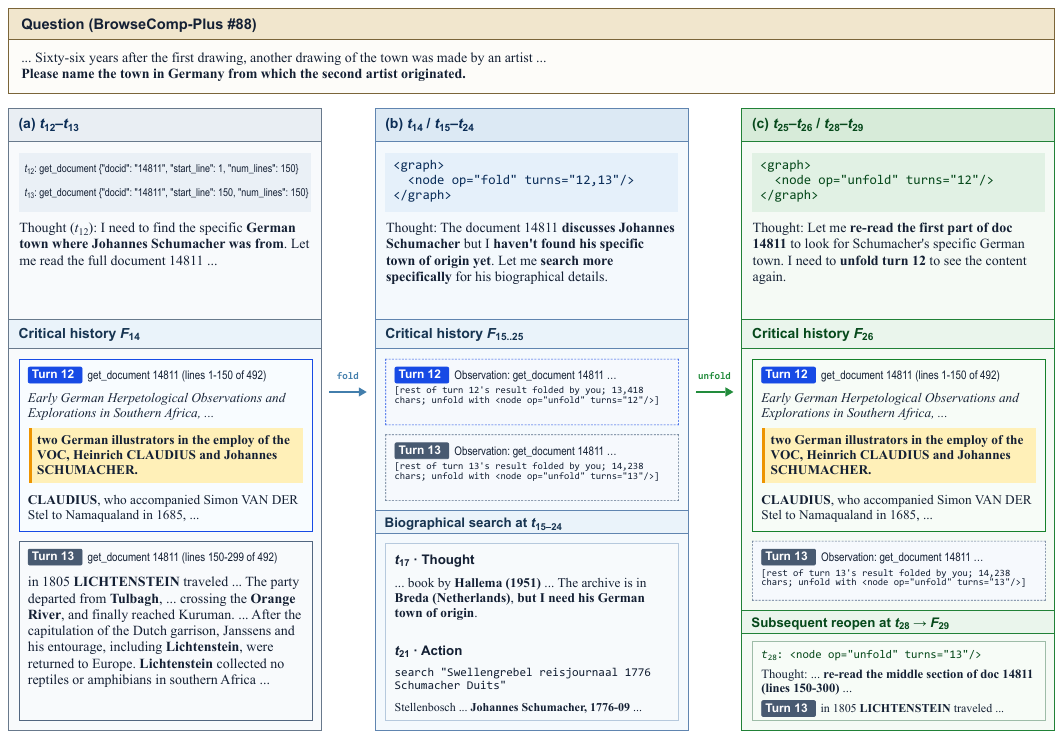}
    \caption{Case study on BrowseComp-Plus task 88, which asks for Johannes Schumacher's German hometown, showing how \sysname{} folds and selectively unfolds document observations with Qwen3.6-27B.}
    \label{fig:case_history}
\end{figure*}

Figure~\ref{fig:case_history} follows BrowseComp-Plus task 88, which asks for the German hometown of an artist.
At turns 12 and 13, the agent reads two windows of a long document and identifies the artist as Johannes Schumacher, but neither window states his hometown.
At turn 14, the agent folds both turns, and each observation is replaced in the context window by a short summary note.
The full text leaves the context window but is retained in the native history that \sysname{} maintains, so it remains recoverable.
Both turns stay folded through turns 15 to 24, during which further searches also fail to find the hometown.
At turn 25, the agent decides to re-read the first window and unfolds turn 12 alone, which restores the observation at its original position and leaves turn 13 folded.

\begin{figure*}[!t]
    \centering
    \includegraphics[width=0.85\textwidth]{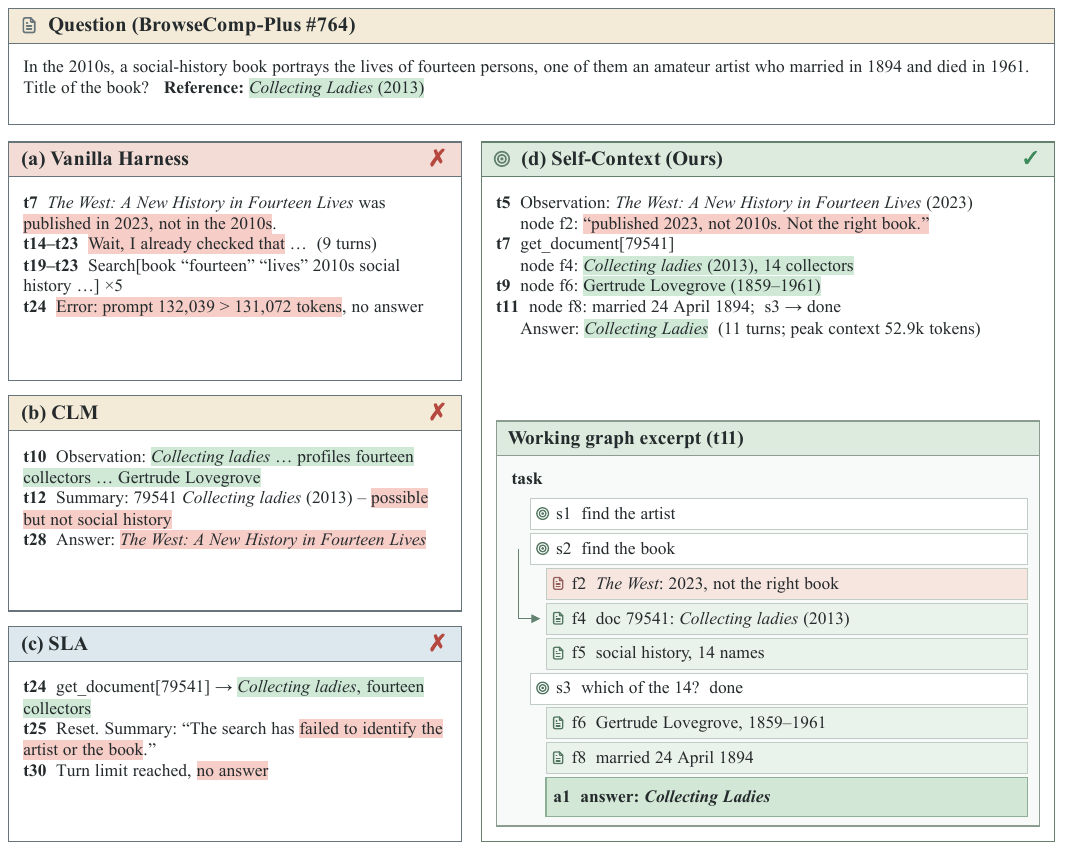}
    \caption{Case study on BrowseComp-Plus task 764, which asks agents to identify a social-history book from biographical clues about an amateur artist, comparing Vanilla Harness, CLM, SLA, and \sysname{}.}
    \label{fig:case764_intro}
\end{figure*}

\paragraph{Graph Management.}
Figure~\ref{fig:case764_intro} follows BrowseComp-Plus question 764, which asks for a 2010s book portraying fourteen lives, with a similarly titled 2023 book as a distractor.
Each baseline obtains key evidence but fails to keep it usable.
Vanilla Harness rejects the distractor at turn 7 yet keeps re-checking it until the context overflows at turn 24.
CLM retrieves the correct book at turn 10, but its summary marks the book as an unlikely match, and it answers with the distractor.
SLA retrieves the correct book at turn 24, but the reset at the next turn discards it.
\sysname{} instead records each finding as a node under its subgoal, so the rejected distractor, the correct book, and the matching person remain clearly linked.
The agent thus avoids blind or mistaken searches and answers correctly in 11 turns, whereas the baselines fail after 24 to 30 turns.

\section{Experimental Details}\label{sec:appendix_exp_details}

\subsection{Benchmarks and Evaluation}\label{sec:appendix_benchmarks}

We use task-specific grading to evaluate outcomes across the three domains.
Table~\ref{tab:benchmark_details} summarizes the evaluation benchmarks and their corresponding Vanilla Harness configurations.

\begin{table*}[!t]
\centering
\setlength{\tabcolsep}{5pt}
\begin{tabular}{@{}p{0.10\textwidth}p{0.30\textwidth}p{0.08\textwidth}p{0.22\textwidth}p{\dimexpr0.30\textwidth-8\tabcolsep\relax}@{}}
\toprule
\textbf{Domain} & \textbf{Benchmark} & \textbf{\# Tasks} & \textbf{Vanilla Harness} & \textbf{Metric} \\
\midrule
Search & BrowseComp-Plus & 830 & ReAct + BM25 & Answer accuracy (\%) \\
Code & Terminal-Bench 2.1 & 89 & mini-SWE-agent & Task success rate (\%) \\
Working & QwenClawBench v1.1 & 100 & OpenClaw & Mean task score (\%) \\
\bottomrule
\end{tabular}
\caption{Benchmark overview.}
\label{tab:benchmark_details}
\end{table*}

The following paragraphs detail the grading procedures and aggregation rules.

\paragraph{BrowseComp-Plus.}
BrowseComp-Plus~\citep{chen2025browsecompplusfairtransparentevaluation} uses a fixed document corpus.
Final answers are graded against reference answers using a shared Qwen3.8-27B judge.

\paragraph{Terminal-Bench 2.1.}
Terminal-Bench 2.1~\citep{merrill2026terminalbenchbenchmarkingagentshard} tasks run in isolated terminal environments with task-specific executable verifiers.

\paragraph{QwenClawBench.}
QwenClawBench~\citep{qwenclawbench1.1} spans eight categories of workspace activities including workflow orchestration and system administration.
Task-specific grading uses automated checks and rubric-based judging according to the benchmark's grading configuration.
The task-specific scores allow partial credit.

\paragraph{Aggregation.}
Performance entries show the mean and sample standard deviation of the three reported run-level scores.
Turns is computed from episode counters or native trajectories of the corresponding execution framework and averaged across runs.
Macro Avg. gives equal weight to the three benchmarks for both performance and Turns.

\subsection{Baselines}\label{sec:appendix_baselines}

The comparisons cover both context-management mechanisms and alternative agent execution frameworks.
Table~\ref{tab:baseline_comparison} summarizes how the evaluated methods represent and update context together with the implementations used in our experiments.

\begin{table*}[!t]
\centering
\small
\renewcommand{\arraystretch}{1.15}
\setlength{\tabcolsep}{4pt}
\begin{tabular}{@{}>{\raggedright\arraybackslash}p{0.20\textwidth}>{\raggedright\arraybackslash}p{0.22\textwidth}>{\raggedright\arraybackslash}p{0.28\textwidth}>{\raggedright\arraybackslash}p{\dimexpr0.30\textwidth-6\tabcolsep\relax}@{}}
\toprule
\textbf{Method} & \textbf{Context representation} & \textbf{Update mechanism} & \textbf{Evaluated implementation} \\
\midrule
Vanilla Harness & Native interaction history & Native harness policies & Native agents listed in Table~\ref{tab:benchmark_details} \\
Mem1~\citep{baselinemem1} & Compact internal state with latest observations & Update memory from previous state and new observations & Prompt and rollout adaptation; no RL \\
Self-Compact~\citep{baselineselfcompact} & Active context with compacted history & Compaction guided by a rubric & Released policy functions with benchmark tools \\
Context-Folding~\citep{baselinecontextfolding} & Main and subtask contexts & \texttt{branch} and \texttt{return} & Branching and folding adaptation; no FoldGRPO training \\
ACM~\citep{baselineacm} & Active context and archived messages & \texttt{manage\_context} and \texttt{query\_memory} & Adapted memory tools; no ACM-specific post-training \\
CLM~\citep{baselineclm} & Editable context file & Edit and synchronize the live context & Released framework with task adapters \\
SLA~\citep{baselinesla} & External state and role-specific contexts & Rebuild contexts for Advisor and Worker calls & Paper prompts with one Worker \\
Spell~\citep{baselinespell} & Contexts constructed by programs & Execute programs generated by the model & Released runtime with tool and transport adapters \\
\midrule
\textbf{\sysname{} (Ours)} & Working graph with selectively folded history & Incremental graph edits; \texttt{fold} and \texttt{unfold} & Framework between the LLM and native harness \\
\bottomrule
\end{tabular}
\caption{Context representations and update mechanisms of the evaluated implementations.}
\label{tab:baseline_comparison}
\end{table*}

The implementation notes below specify context-retention rules and the handling of auxiliary model calls.

\paragraph{Vanilla Harness.}
Vanilla Harness provides the native execution reference for each benchmark.
We use the ReAct search agent~\citep{yao2023reactsynergizingreasoningacting} with BM25 retrieval for BrowseComp-Plus, mini-SWE-agent~\citep{yang2024sweagent} for Terminal-Bench 2.1, and OpenClaw (Footnote~\ref{fn:openclaw}) for QwenClawBench.
These runs retain the corresponding harness's context-management policies without adding a separate context-management method.

\paragraph{Mem1.}
Our Mem1~\citep{baselinemem1} adaptation retains the original task prompt together with the latest model reply and newly returned tool results.
The model is prompted to maintain an \texttt{<IS>} block.

\paragraph{Self-Compact.}
For Self-Compact~\citep{baselineselfcompact}, auxiliary self-check and compaction calls use the same task model and count toward its episode-level model-call limit.

\paragraph{Context-Folding.}
In Context-Folding~\citep{baselinecontextfolding}, the resumed parent context retains the branch's returned outcome and omits its intermediate interactions.

\paragraph{ACM.}
In our ACM~\citep{baselineacm} adaptation, a \texttt{manage\_context} call compresses the interaction segment accumulated since the preceding compaction while preserving the system prompt and original task.
The original messages are archived on disk before the segment is replaced by a compact account of explored paths and conclusions.
The agent can subsequently use \texttt{query\_memory} to request information from the archived messages.

\paragraph{CLM.}
Our CLM~\citep{baselineclm} evaluation uses the released framework with task adapters.
The framework mirrors the interaction context in an editable file while keeping the system prompt and task fixed.
The model edits this file through shell commands.
Accepted edits are parsed back into messages and synchronized with subsequent model inputs.
Near the context budget, the harness prompts compaction and applies a length-reducing \texttt{shrink} gate.
Context-edit turns are excluded from the step limit while all model calls remain recorded.

\paragraph{SLA.}
In our SLA~\citep{baselinesla} adaptation, the Advisor issues the initial assignment and refreshes it after every three Worker turns using state recorded by the harness.

\paragraph{Spell.}
We evaluate Spell~\citep{baselinespell} using its released runtime with benchmark tool and model-transport adapters.
The model generates executable programs that control tool use and construct the context for subsequent model calls.
The runtime evaluates these programs, allowing execution flow and context construction to be specified within the generated program.

\subsection{Additional Analysis of Agent Behavior}\label{sec:appendix_behavior}

\begin{figure*}[!t]
    \centering
    \includegraphics[width=0.8\textwidth]{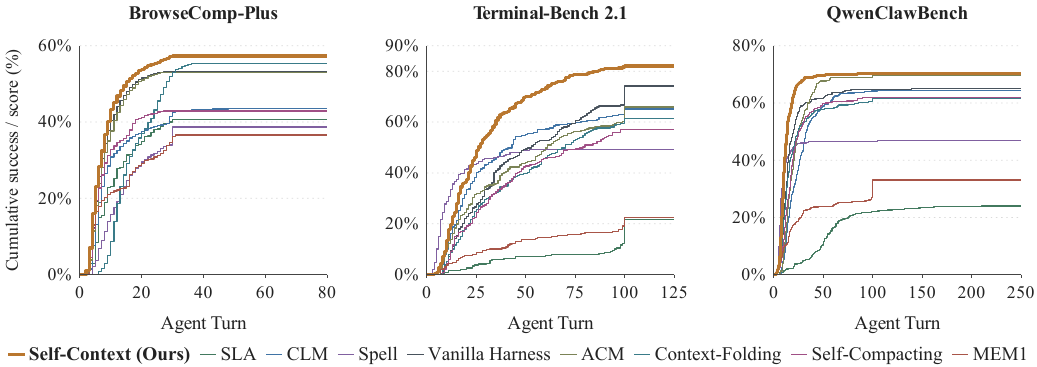}
    \caption{Cumulative success by agent turn. Each curve shows the success rate or score reached within a given number of turns, for nine methods with Qwen3.8-27B.}
    \label{fig:cumulative_success}
\end{figure*}

\textbf{\sysname{} solves more tasks than every baseline and reaches their final performance in fewer turns.}
As shown in Figure~\ref{fig:cumulative_success}, \sysname{} attains the highest final success on all three benchmarks, at 57.3\% on BrowseComp-Plus, 82.0\% on Terminal-Bench 2.1, and 70.2\% on QwenClawBench.
\sysname{} reaches the final performance of Vanilla Harness in 19, 61, and 22 turns on BrowseComp-Plus, Terminal-Bench 2.1, and QwenClawBench, whereas Vanilla Harness needs 27, 100, and 139.

\begin{figure*}[!t]
    \centering
    \includegraphics[width=0.8\textwidth]{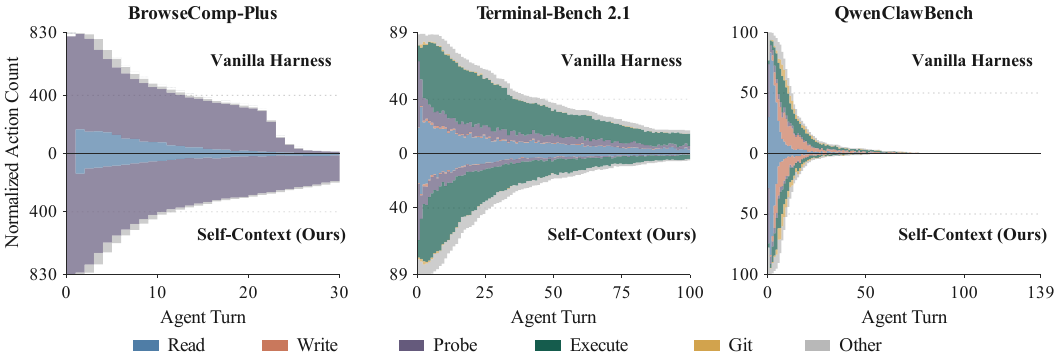}
    \caption{Distribution of action types over agent turns. For each benchmark, Vanilla Harness is plotted above the
axis and Self-Context below, both with Qwen3.8-27B.}
    \label{fig:action_distribution_38}
\end{figure*}

\textbf{The behavioral shift persists with a different backbone.}
We repeat the action distribution analysis of Section~\ref{sec:exp_analysis} with Qwen3.8-27B (Figure~\ref{fig:action_distribution_38}).
\sysname{} and Vanilla Harness share the same dominant actions on every benchmark.
On BrowseComp-Plus, \sysname{} raises Probe activity by 11.1\% and lowers Read activity by 19.8\% relative to Vanilla Harness.
On Terminal-Bench 2.1, Execute activity falls by 30.6\%.
On QwenClawBench, Read, Write, and Execute activities fall by 30.6\%, 31.5\%, and 34.1\%, respectively.
Each change follows the same direction as with Qwen3.6-27B.

\begin{figure*}[!t]
    \centering
    \includegraphics[width=\textwidth]{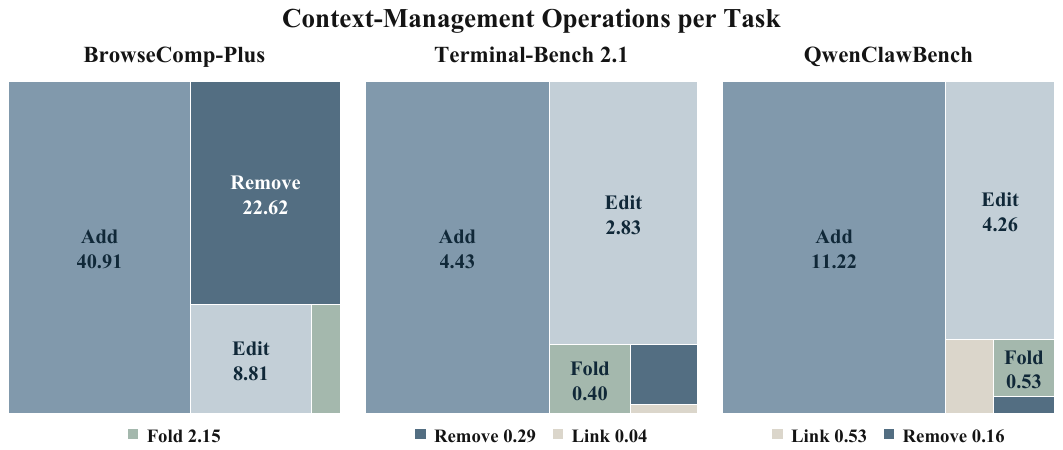}
    \caption{Average number of recorded context-management operations per task for \sysname{} with Qwen3.8-27B.}
    \label{fig:context_operations_38}
    \vspace{1.2em}
    \includegraphics[width=\textwidth]{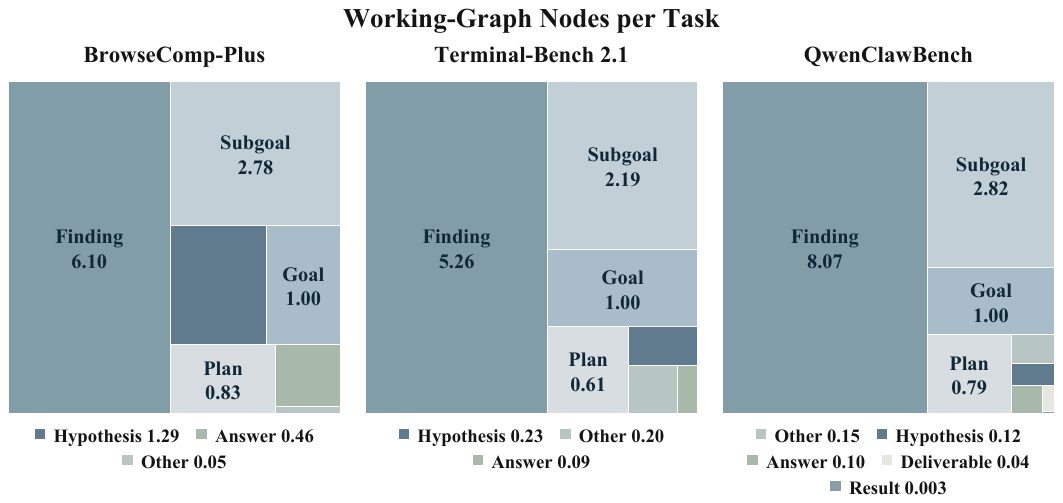}
    \caption{Average number of working-graph nodes per task for \sysname{} with Qwen3.8-27B.}
    \label{fig:graph_treemaps_38}
\end{figure*}

\textbf{The agent keeps revising its graph on every benchmark.}
As shown in Figure~\ref{fig:context_operations_38}, the \texttt{edit}, \texttt{remove}, and \texttt{link} operations, which all act on existing content, account for 43.4\%, 41.7\%, and 30.6\% of all graph operations on BrowseComp-Plus, Terminal-Bench 2.1, and QwenClawBench, respectively.
The agent thus treats the graph as a state to keep current and not as an append-only record.
On BrowseComp-Plus, the agent revises mainly by removal, with \texttt{remove} operations 55\% as frequent as \texttt{add} operations.
On the search task, many leads pursued during search are later superseded, so the agent removes their nodes.
On Terminal-Bench 2.1 and QwenClawBench, the pattern reverses, with \texttt{edit} operations outnumbering \texttt{remove} operations by factors of 9.7 and 26.6.
Nodes there record steps and environment facts that stay valid, so progress is captured by updating them in place.

\textbf{Tasks are consistently decomposed across benchmarks.}
According to Figure~\ref{fig:graph_treemaps_38}, each Goal is split into 2.8, 2.2, and 2.8 Subgoals on average on BrowseComp-Plus, Terminal-Bench 2.1, and QwenClawBench.
The remaining node types follow the nature of the task.
BrowseComp-Plus asks for an unknown answer that the agent must propose and verify, which lifts Hypothesis nodes to 10.3\% of the graph, against 2.4\% and 0.9\% on the other two benchmarks.
Terminal-Bench 2.1 and QwenClawBench specify the objective in advance and require the agent to track the state of its environment, which lifts Finding nodes to 54.9\% and 61.7\%, against 48.8\% on BrowseComp-Plus.

\end{document}